\pdfoutput=1

\documentclass[11pt]{article}

\usepackage{acl}
\usepackage[table]{xcolor} 

\usepackage{times}
\usepackage{latexsym}
\usepackage{graphicx} 
\usepackage{booktabs} 
\usepackage{lipsum} 
\usepackage{stfloats}
\usepackage{tabularx}
\usepackage{soul}
\usepackage{adjustbox}
\usepackage{appendix}
\usepackage{ctable}
\usepackage{amssymb}
\usepackage{mathtools, nccmath}
\usepackage{amsmath}
\usepackage{stmaryrd}  
\usepackage{caption}
\usepackage{subcaption}
\usepackage{multirow}
\usepackage{epstopdf}

\usepackage{paralist} 
\usepackage[utf8]{inputenc}
\usepackage{multirow}
\usepackage{xstring}
\usepackage{paralist} 
\usepackage[T1]{fontenc}

\usepackage[utf8]{inputenc}

\usepackage{microtype}

\usepackage{inconsolata}

\title{MoraLex: Crowdsourced Moral Foundations Norms for 26k English Words}

\author{Saif M. Mohammad  \\
  National Research Council Canada \\
  {\tt saif.mohammad@nrc-cnrc.gc.ca} }
  
\begin{document}
\maketitle
\begin{abstract}
Research in moral psychology has shown that people often draw on moral concerns along five primary dimensions aka moral foundations (MFs): authority--subversion, care--harm, fairness--cheating, loyalty--betrayal, and purity--degradation. We obtain human norms of word--MF associations for over 26k English words with all five MFs. We call it MoraLex. We use MoraLex to determine: (1) The extent to which native English speakers have normative lexical associations with moral foundations.
(2) The extent to which individual foundation correlate with each other and with emotions. And, 
(3) The rate at which children acquire moral vocabulary.
Through these and other experiments it enables, MoraLex can shed light on how we acquire and dispense moral judgment.


\end{abstract}

\section{Introduction}
For millennia, and across cultures, great thinkers and lay-people alike have pondered over what is right and wrong, what is fair and unfair,  how to lead a virtuous life and how to reduce suffering, conflict, exclusion, and injustice. Today, many of these and related questions are studied within moral psychology---a field that examines  how people make moral judgments, develop moral beliefs, respond to moral rules and norms, and how these vary across people and cultures. One of its more influential theories in recent years is the Moral Foundations Theory (MFT) \cite{haidt_emotional_2001,graham_moral_2013}. It postulates that people often draw on moral concerns along five primary moral foundations (MFs). Each foundation is a dimension with a virtue pole and a vice pole:\footnote{In moral psychology, \textit{virtue} and \textit{vice} often refer to positively and negatively valenced expressions of moral concerns, respectively. These labels describe how language frames a concern, not whether a particular action is objectively right or wrong.} 
\begin{compactitem}
\item  Authority--Subversion (A--S): related to respect for roles, rules, and leadership.
    \item Care--Harm (C--H): related to protecting others and responding to suffering.
\item  Fairness--Cheating (F--Ch): related to reciprocity, equal treatment, and justice.
\item  Loyalty--Betrayal (L--B): related to serving the interests of one's own group and community.
\item  Purity--Degradation (P--D): related to ideas of purity, contamination, and what is sacred.
\end{compactitem}
\noindent While it is often argued that human tendencies towards the above foundations have developed due to their evolutionary benefits, it has also been shown that much of human norms on morality are acquired through culture. Thus, different cultures are expected to have both similarities and differences in what is judged to be morally appropriate; and moral norms change over time.  

Language is a particularly rich modality for human beings to develop and express moral intuitions. Thus, there has been growing interest in studying moral norms through language, including: religious texts \cite{alpaslan2024moral}, political speeches \cite{takikawa2020moral}, social media discourse \cite{hoover2020moral}, film and TV \cite{bilandzic2017morality}, news media \cite{xu2023objectivity}, and childrens' speech \cite{ramezani2024quantifying}.
This has gone hand-in-hand with the development of lexical resources such as moral foundation lexicons: word lists researchers use to identify language associated with moral concerns such as care, fairness, loyalty, etc. 
They are often created by moral theorists and some have been expanded using synonym lists and embeddings.
However, existing MF lexicons are relatively small in terms of their coverage. Even the most influential and largest of these include entries for only about 400 to 600 words per MF.
They also only mostly cover words that denote or are highly associated with the foundations (and usually miss moderate- and low-association words).

Thus, several important questions remain unanswered, such as: To what extent do native speakers of a language agree on MF associations of words? How do these assessments vary across cultures? To what extent are associations with MFs a part of word meaning? Are only a few hundred words associated with each MF or is the set of such words much larger?  

\noindent{\textbf{Our Work.}} We compiled word--MF norms for over 26k English words with each of the five moral foundations: A--S, C--H, F--Ch, L--B, and P--D. Together, we will refer to these ratings as the \textit{Moral Foundations Lexicon (MoraLex)}.
The number of entries in MoraLex is an order of magnitude greater than existing lexicons.
MoraLex was created by crowdsourcing and involved more than 1000 participants. The idea is that native speakers of a language are experts in how they perceive and use moral language. 
Thus, the lexicon captures descriptive norms (how people use language and how they perceive word--MF associations); these are not normative (how people should use language).
We applied a number of quality control measures during the annotation process to ensure careful and responsible responses. 
We observed that for each foundation, about 40\% to 60\% of the words are associated to some degree with the virtue and vice poles (categorized into slightly, moderately, and highly associated words). 

\noindent \textbf{We use MoraLex to explore:}
\setdefaultleftmargin{1em}{}{}{}{.5em}{.5em}
\begin{compactenum}
    \item \textbf{whether words have normative associations with moral foundations.} In other words,
if we compare the MF association responses for a large number of words from a large number of people, will their individual assessments vary wildly from each other or will they be mostly consistent. This tells us how finely speakers of a language are able to use words to convey morality. (\S \ref{sec:shr})

    
    \item \textbf{the extent to which individual foundations correlate with each other and with emotions.} Specifically, which words that express an association with one MF also express an association with another MF; and the correlation of MFs with affective dimensions (valence, arousal, dominance) and emotion categories (fear, anger, sadness, etc.). Exploring these questions sheds light on how MFs relate to emotions, and therefore, our behaviour. (\S \ref{sec:corrs})
    
    \item \textbf{the rate at which children acquire MF words and how these change with age.} These shed light on how moral foundations develop and on the relative importance of the two poles of each of the MFs by age. (\S \ref{sec:children}) 
\end{compactenum}
\noindent Due to its large coverage and high reliability, 
we expect MoraLex to enable a wide range of research and applied work.
In psychology and the cognitive sciences, it makes it possible to study how moral concepts are acquired, represented, and processed, for example through links with age-of-acquisition, concreteness, and emotion norms. In the social and political sciences, it supports large-scale analysis of moral framing in news, political speech, and online discourse, including polarization and cross-cultural comparison. In the digital humanities and media studies, it makes it possible to trace moral arcs in literature, film, and television.\footnote{Lexicon-based methods can be noisy when used to infer semantics of individual sentences; however, \citet{teodorescu-mohammad-2023-evaluating} show that they produce highly accurate emotion arcs in text streams. 
(As they draw inferences at an aggregate level, a marked increase in harm concerns about \textit{globalization}, for example, is often accompanied by a marked increase in harm-associated words in tweet streams.) MoraLex is thus 
well suited for aggregate-level tasks such as tracking moral arcs across narratives, where its transparency, scale, and low cost are clear advantages over opaque models.} 
In NLP and AI, it can serve as a source of interpretable features for classifiers, for identifying interpretable directions in embeddings, and as a tool for probing and steering the moral tendencies of language models. Crucially, the human ratings of moral foundations act as a grounding, alignment, and evaluation fulcrum for AI systems that increasingly read, generate, and reason about moral content.\footnote{An analog of this in emotions, is the use of human ratings of valence and arousal to validate steering vectors of emotions in LLMs \cite{sun2026,vanderben2026}.}

Since a lexicon is transparent, inexpensive, and easy to apply to any text, MoraLex makes moral analysis available to researchers and practitioners who lack the resources to annotate data or train models of their own.
We make MoraLex freely available for research. 


\section{Related Work}

Several theories have been proposed to explain the basic structure of morality.
The 
Moral Foundation Theory (MFT) \cite{haidt_emotional_2001,graham_moral_2013} postulates that people form moral judgments quickly and intuitively; reasoning often comes later and explains or justifies the judgments afterward. In contrast, rationalist and developmental approaches \cite{turiel2015moral} 
argue that	moral understanding develops through reasoning about justice, rights, welfare, and social rules. 
Relational 
theory \cite{fiske1992four} argues that moral evaluation is mainly about how people maintain social relationships. 

Common to many theories are foundations that they consider central to the formation of moral judgment. Care--Harm is one of the main five in MFT, but is also central to Dyadic Morality \cite{doi:10.1177/1088868317698288} and Social Domain Theory \cite{turiel2015moral}. 
Fairness--Cheating is included in MFT, Social Domain Theory, and Relational Model Theory (where it appears as \textit{equality matching} and \textit{proportional exchange}) \cite{fiske1992four}.
Loyalty--Betrayal and Authority--Subversion from  MFT correspond roughly to community in Three Ethics \cite{shweder2013big}. Similarly, Purity--Degradation of MFT corresponds to Divinity in Three Ethics.
Thus, MoraLex 
is useful in the context of many moral theories 
(not just MFT). 

Lexical resources have long been used to study thought and cognition. For example, word--emotion lexicons have been used extensively to study emotions \cite{mohammad2013crowdsourcing,murthy2021review}, and pronoun lists to study self-focus, social relationships, and psychological well-being \cite{campbell2003secret}.
Notable MF lexicons created to study morality, include the Moral Foundation Dictionary (MFD) \cite{graham2009liberals}, MFD2 \cite{frimer2017moral}, and eMFD \cite{hopp2021extended}.
MFD has about 50 lexical entries per MF (324 total entries across five MFs). These are author-compiled words, synonyms, and antonyms for each of the five foundations. MFD2 has about 420 lexical entries per MF (roughly 2,100 entries in total). These started with author-selected seed terms for each foundation, then expanded using word-embedding similarity, and manually reviewed. e-MFD has about 600 lexical entries per MF (roughly 3,000 words across the five foundations).	The words are assigned probabilistic foundation associations based on human annotations. A word can have weak or mixed associations rather than a single fixed label as in MFD and MFD2.

In contrast, MoraLex was created by large-scale crowdsourcing and includes entries for more than 26k English words for each MF (130k entries in total). It should also be noted that there is value in having lexicons created in different ways. While many of the past lexicons were created by theorists and experts who study morality, it is also useful to capture how a large number of people (without explicit training in morality) perceive word--moral associations. Additionally, here for the first time, we have annotations from two very different regions: US and India. 




\section{Eliciting Human Ratings of Word--Moral Foundation Associations}
\label{sec:data}

We created a repository of word--moral foundation association norms as per the steps below.\\[3pt]
\noindent {\bf 1. Term Selection.} 
Our goal was to include a large set of common English words, while placing particular emphasis on terms with emotional associations rather than including a large proportion of emotionally neutral terms. To achieve this, we used the NRC VAD Lexicon \cite{mohammad-2018-obtaining} as our source of terms. Version 2 of the lexicon contains approximately 44K common English words annotated for valence, arousal, and dominance. Valence (or sentiment) scores range from $-1$ (maximally negative) to $+1$ (maximally positive), with scores 
around 0 generally corresponding to neutral valence. Based on a manual examination of the valence scores, we excluded terms with scores between $-0.2$ and $+0.2$. This threshold allowed us to retain all clearly non-neutral terms while also including many  neutral and slightly-valenced words. 
The resulting set contained 26,188 unigrams. We also examined the moral foundations literature and Merriam Webster Dictionary to identify about 200 words that were strongly indicative of the two poles of each moral foundation. These were used to anchor the MF dimensions as described in Step 2, but were also included as source terms (if not already included in the 26,188 unigrams). 
\\[3pt]
\noindent{\bf 2. Moral Foundation Questionnaires.}
The questionnaires used for the annotation of each of the moral foundations were developed and refined through several rounds of pilot annotation. We provided annotators with detailed instructions, including guidance to consider the predominant sense of a word when it was ambiguous, as well as example questions accompanied by appropriate responses (see Appendix). The main instruction and the question presented to participants for the authority--subversion annotations are shown in Figure \ref{fig:auth-q}.


\definecolor{dg}{RGB}{0,100,0}
\definecolor{do}{RGB}{200,100,0}

\begin{figure}[t]
\centering
{\small\raggedright\setlength{\baselineskip}{1.04\baselineskip}
\setlength{\parskip}{0pt}\setlength{\parindent}{0pt}
\textbf{Consider Authority to be a broad category that includes:}\par
{\setlength{\leftskip}{3mm}
\textcolor{dg}{Core Authority Terms:} \textit{hierarchy, order, leadership, command, rule, governance, structure, discipline, status}\\
\textcolor{dg}{Respect, Deference Terms:} \textit{respect, obedience, compliance, deference, loyalty, honor, reverence, esteem, subservience}\\
\textcolor{dg}{Duty, Hierarchy, Establishment Terms:} \textit{obligation, duty, responsibility, role, tradition, custom, protocol, decorum}\\
\textcolor{dg}{Institutional, Social Order Terms:} \textit{law, legal, regulation, enforcement, commandment, chain-of-command officer}\\
\textcolor{dg}{Stability, Social Cohesion Terms:} \textit{stability, unity, cohesion, orderliness, discipline, structure, legitimacy}\par}
\vspace{2pt}
\textbf{Consider Subversion to be a broad category that includes:}\par
{\setlength{\leftskip}{3mm}
\textcolor{do}{Core Subversion Terms:} \textit{subversion, defiance, rebellion, revolt, uprising, mutiny, insubordination, dissent, resistance}\\
\textcolor{do}{Disrespect, Disobedience Terms:} \textit{disrespect, disobedience, noncompliance, contempt, disregard, irreverence, mockery}\\
\textcolor{do}{Anti-Hierarchy, Anti-Establishment Terms:} \textit{radical, revolutionary, breaking rules, defiance, nonconformity}\\
\textcolor{do}{Disorder, Breakdown of Social Order Terms:} \textit{chaos, disorder, lawlessness, instability, disruption, upheaval}\\
\textcolor{do}{Delegitimization Terms:} \textit{illegitimate, corrupt, tyrannical, oppressive, abuse of power, despot}\par}
\vspace{2pt}
Q1. $<$term$>$ is often associated with:\par
\vspace{2pt}
\setlength{\tabcolsep}{0pt}\renewcommand{\arraystretch}{0.95}
\hspace*{1em}\begin{tabular}{@{}p{0.42\columnwidth}l@{}}
3: high authority & -1: slight subversion\\[1pt]
2: moderate authority & -2: moderate subversion\\[1pt]
1: slight authority & -3: high subversion\\[1pt]
\multicolumn{2}{@{}l}{0: not associated with authority or subversion}\\
\end{tabular}\par}
\caption{Core Authority--Subversion Question.}
\vspace*{-3mm}
\label{fig:auth-q}
\end{figure}

\noindent{\bf 3. Quality Control Measures.}
Annotation quality can suffer for a number of reasons, including: participants who may respond too quickly, without reading the instructions and questions carefully, annotation fatigue, etc. In rare cases, even diligent annotators may misunderstand some aspect of the questionnaire. Therefore, it is useful to catch such cases early and guide the annotator towards successful annotation, rather than discovering this at the end. 
To this end, we use gold (control) questions as described below.

About 2\% of the questions were annotated in advance by the authors and interspersed throughout the annotation set. These questions, referred to as \textit{gold} or \textit{control} questions, were used to assess annotation quality.

Half of the gold questions provided immediate feedback to annotators when they selected an incorrect response, in the form of a pop-up message on the screen. We refer to these as \textit{popup gold} questions. This mechanism helps prevent annotators from completing a large number of instances incorrectly without realizing that they have misunderstood the task or instructions.

However, it is possible that annotators may share answers to gold questions with each other, despite such sharing being prohibited by the annotation terms. To address this, the remaining half of the gold questions were used solely to monitor annotation quality, without providing feedback when an incorrect response was selected. We refer to these as \textit{no-popup gold} questions. 

We track the extent to which an annotator is providing appropriate responses to the popup and no-popup gold throughout the annotation process to identify high quality annotators and to stop obtaining further annotations from others (more in Step 5 ahead).\\[3pt]
%
\noindent{\bf 4. Crowdsourcing and Demographics.} 
Each MF questionnaire was set up on the crowdsourcing platform {\it Mechanical Turk} in multiple batches in early 2026  (one foundation at a time).
We solicited ten annotations per word for each foundation from English speakers from around the world. Since we compensated workers even when we had to discard the work of some who failed the quality checks, for the final AMT task on Purity, we  only had the budget to get six annotations. However, as shown ahead, this was sufficient to obtain high-quality aggregated word--purity scores (see Section 4 ahead).

The vast majority of annotators were from US and India (as is common for MTurk tasks). This also meant that we could compare how people from US and India perceive word--foundation associations.
The average age of the annotators was 37 years. About 54\% of the annotators marked themselves as male and about 46\% as female.
The annotation task was approved by 
our institution's review board. 


\noindent{\bf 5. Discarding Suspect Annotations.} 
If annotator accuracy on the gold questions (either popup and no-popup) fell below 80\%, then no further annotations were requested from them. All responses from these annotators were discarded, although they were still compensated for their work.
 See Table~\ref{tab:ann} for summary statistics of the annotations.\\[-13pt]

\begin{table*}[t!]
\centering
\small{
\begin{tabular}{lrrrrrrrr}
\hline 

{\bf MF} 	& \bf \#words	    &\bf \#Annotations &\bf MAI  &\bf SHR ($\rho$)		 &\bf SHR ($r$) \\\hline
Authority--Subversion 		& 26,164    & 251,708  & 9.6 	& 0.923 &0.949\\
Care--Harm 		& 26,156    & 241,845  & 9.3 	& 0.949 &0.965\\
Fairness--Cheating 		& 26,185    & 259,365  & 9.9 	& 0.943 &0.957\\
Loyalty--Betrayal 		& 26,226    & 249,585  & 9.5 	& 0.965 &0.969\\
 Purity--Degradation 		& 26,258    & 131,376  & 5.0 	& 0.966 &0.978\\

 \hline
\end{tabular}
}
\caption{\label{tab:ann} {A summary of the MoraLex annotations.  MAI = mean  annotations per word. As the work of some annotators was discarded after quality checks, MAI is less than 6 for Purity and less than 10 for the other foundations. SHR = split-half reliability. SHR around 0.95, measured through both Spearman rank and Pearson's correlations, indicate very high reliability.}
}
\end{table*}

 \begin{figure*}[t]
	     \centering
	     \includegraphics[width=0.9\textwidth]{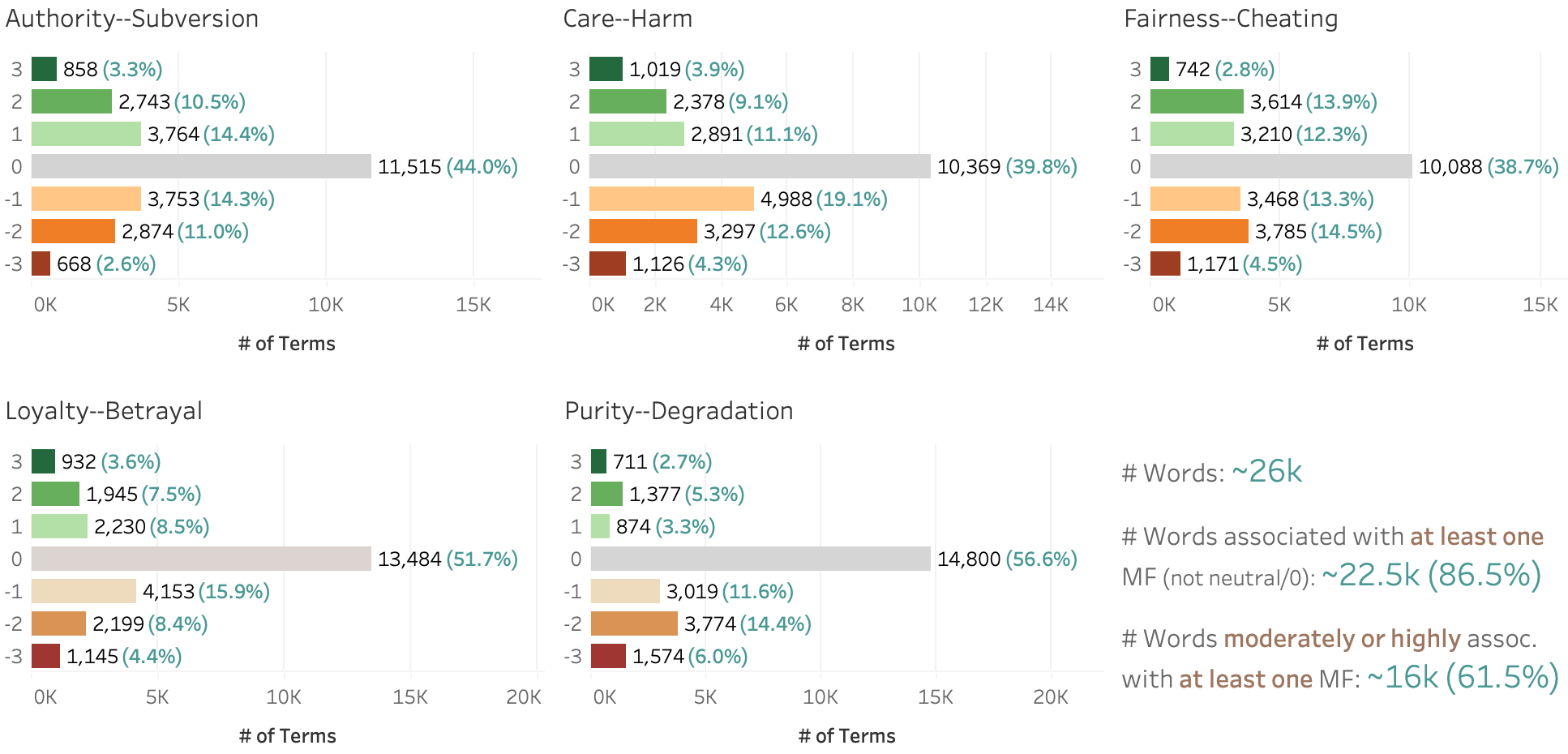}
	    \vspace*{-1mm}
      \caption{Distribution of terms in MoraLex: number (and percentage) of terms associated with Dyadic MF classes.}
	     \label{fig:mf-distrib}
\vspace*{-1mm}
	 \end{figure*}

\noindent{\bf 6. Aggregation.} 
For each word--MF pair, every annotator response was mapped to an integer from -3 (high subversion/harm/cheating/...) to 3 (high authority/care/fairness/...). The final word--MF score for each term is the average score it got from each of the annotators. We will refer to them as the 
\textbf{dyadic (bipolar) MF scores}, 
or simply \textbf{MF scores}, for short. 

The dyadic lexicon splits into three disjoint sets: words with positive scores form the \textit{virtue} set (with \textbf{virtue scores (unipolar)}), words with negative scores form the {\it vice} set (and are listed with the absolute values of their scores: \textbf{vice scores (unipolar)}), and words with score zero form a \textit{neutral} set that belongs to neither pole.

We also provide absolute values of the full range of scores as a way to track the magnitudes of the associations of the words with the foundation, regardless of the pole (virtue or vice). 
We will refer to these as 
the {\bf moral salience scores (unipolar)}.
Moral salience scores are useful when tracking presence of the foundation in text, regardless of whether the mentions are virtues or vices. For example, if one wants to know the extent to which people mention care--harm themes in the context of \textit{immigration}, in tweets.


Additionally, we created an ordinal class version of the Dyadic MF scores by rounding average scores to the nearest integer: $\pm$3, $\pm$2, and $\pm$1 map to \textit{high}, \textit{moderate}, and \textit{low} virtue (+) or vice ($-$), and 0 to \textit{neither}.
We call these \textbf{Dyadic MF classes}. The ordinal class version of the 
moral salience scores was created similarly: $\pm$3, $\pm$2, and $\pm$1 map to \textit{high}, \textit{moderate}, and \textit{low} MF, and 0 to \textit{neither}. These are the \textbf{Moral Salience classes}.

We refer to the full set of
 words
 along with all their 
 scores and categorical labels  
 as the {\it NRC Moral Foundation Lexicon - MoraLex}. 
(Tables \ref{tab:eg-A} through \ref{tab:eg-P}  in the Appendix show randomly drawn example entries.)

Figure \ref{fig:mf-distrib} shows the distribution of the different (Dyadic) MF classes. 
Observe that the neutral (0) varies from $\sim$40\% for F--Ch and C--H to  $\sim$57\% for P--D. In other words, the percentage of terms associated with each of the MFs varies from $\sim$43\% for P--D to  $\sim$60\% for F--Ch and C--H. Thus indicating that a substantial number of words are associated with moral foundations.

The percentage of words associated with the vice side of an MF is generally higher than the percentage of words associated with the virtue side of the dimension. This asymmetry is consistent with earlier work on valence asymmetry --- in general language tends to have a richer vocabulary for negative concepts than for positive concepts. One of the hypotheses explaining this is the Anna Karenina principle---success/positive valence depends on getting many necessary things right, whereas failure/negative valence can result from any one of several things going wrong. The name comes from the opening line of Tolstoy’s Anna Karenina: ``All happy families are alike; each unhappy family is unhappy in its own way.''.
Applying this to moral foundations, we speculate that there are many more ways to harm, cheat, betray, etc.\@ (and therefore more ways to express these ideas through words) compared to the number of ways to express care, fairness, loyalty, etc. Further, moral flourishing may require sufficient alignment between many foundations (restricted vocabulary), whereas moral failure has many different paths (more diverse vocabulary).

\section{Normativeness of Word--MF Associations}
\label{sec:shr} 

A central question of this work is whether words have normative associations with moral foundation. In other words,
if we ask a large number of people to place words on MF scales, will their individual assessments vary wildly from each other or will they be mostly consistent?
If the degree of normativeness is high, then repeated independent manual
annotations from multiple respondents should result in similar word--MF scores.
To quantify this, we calculate
average {\it split-half reliability (SHR)} over 1000 trials.\footnote{SHR is a common way to determine reliability of responses to generate scores on an ordinal scale 
\cite{weir2005quantifying}.} 

The set of annotations for an
item are randomly split into two halves. Two separate sets of scores are aggregated, just as described in Section 3 (bullet 6), from the two halves. 
Then we determine how close the two sets of scores are (using a metric of correlation). 
This is repeated 1000 times and the correlations are averaged.

The last two columns in Table~\ref{tab:ann} show the results (split half-reliabilities) for MoraLex annotations. Spearman rank and Pearson correlation scores of around 
0.95 indicate very high reliability.\footnote{For reference, if the annotations were random, then repeat annotations would have led to an SHR of 0. Perfectly consistent repeated annotations lead to an SHR of 1.}
Note also that even though we were able to obtain only six annotations per word for Purity, the SHR was still very high.
This gives credence to the idea that, despite there being some cultural and regional variation, speakers of a language have a substantial shared understanding of the degree to which moral foundations are associated with word meaning.




\section{How are the Foundations Related to Each Other and to Emotions?}
\label{sec:corrs}

Studying how individual moral foundations relate to one another and to emotions helps us understand how moral judgments are formed, how people feel when such judgments are forming, and how people respond when moral norms are violated. Moral foundations such as care, authority, loyalty, etc.\@ may reinforce one another, compete, or manifest in different combinations. Mapping these relationships can reveal whether moral concerns form broader patterns and whether some foundations play a more central role in people’s moral outlooks.

Emotion categories such as sadness, anger, and disgust can accompany particular moral concerns and may help shape moral judgments. Examining these links can clarify whether an emotion is associated with one foundation, several foundations, or a broader moral profile.
Together, these relationships can help researchers build more complete accounts of moral judgment. We note that a connection between a foundation and an emotion is an association, not proof that one causes the other.
With the first large-scale lexicon of word--MF associations,
we can now study these relations.


 \begin{figure}[t]
	     \centering
	     \includegraphics[width=0.45\textwidth]{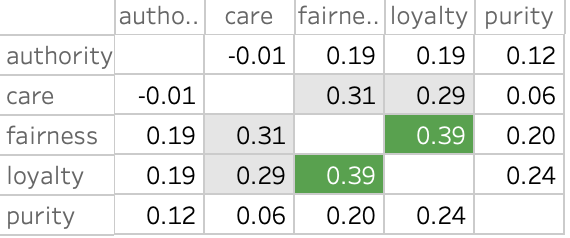}
      \caption{Virtue--virtue Pearson correlations.}
	     \label{fig:virtue-corrs}
	 \end{figure}

 \begin{figure}[t]
	     \centering
	     \includegraphics[width=0.45\textwidth]{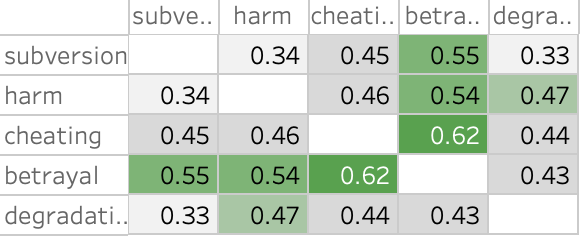}
      \caption{Vice--vice Pearson correlations.}
	     \label{fig:vice-corrs}
	 \end{figure}

\noindent {\bf MF--MF Correlations:} Since virtue and vice poles of the same foundation can have different patterns, we use the split MF scores (virtue, vice scores) from MoraLex for these experiments. 
Figure \ref{fig:virtue-corrs} and \ref{fig:vice-corrs} 
show the correlations between pairs of virtues and between pairs of vices, after excluding words that are neutral for both members of the pair.\footnote{High number of neutrals inflate correlations.}

\noindent {\it Virtue--virtue and vice--vice correlations differ substantially.} Correlations among virtues are weak (mean $r\approx0.20$; range $-0.01$ to $0.39$), whereas correlations among vices are moderate (mean $r\approx0.46$; range $0.33$ to $0.62$). 
Every vice pair correlates more strongly than the corresponding virtue pair. 
Among virtues, the strongest correlations are among fairness, care, and loyalty.
Among vices, betrayal is the hub. It correlates most strongly with cheating, subversion, and harm. 

\noindent {\bf Discussion.}
These results show that often if a word evokes one vice, then it tends to evoke others as well. This has implications in understanding wrongdoing, especially proscriptive morality (what one should not do) \cite{janoff2009proscriptive}. It suggests that individual wrongdoings may often be seen as a violation of multiple foundations and that the language of negative moral judgment can often convey a violation of multiple foundations. 
In contrast, the language of virtues is 
largely distinct.

 \begin{figure}[t]
	     \centering
	     \includegraphics[width=0.45\textwidth]{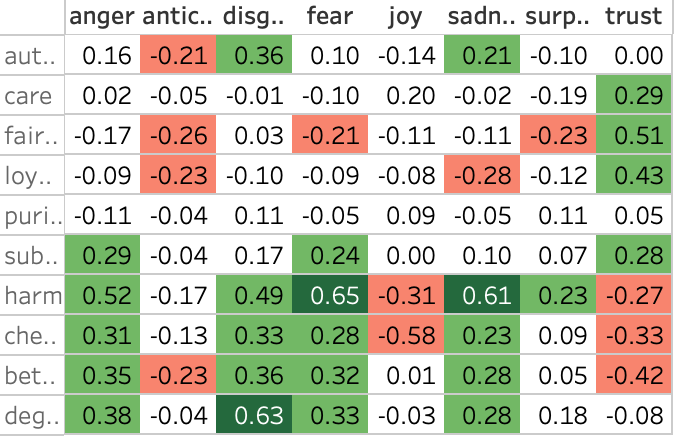}
      \caption{Pearson correlns.\@ of MF poles with emotions.}
	     \label{fig:mfvv-catemo}
\vspace*{-2mm}
	 \end{figure}
\noindent {\bf MF--Emotion Correlations:} Figure \ref{fig:mfvv-catemo} shows the correlations between the split poles (virtues, vices) and discrete emotions (sadness, fear, etc.). The word--emotion association scores are taken from the NRC Emotion Intensity Lexicon \cite{LREC18-AIL}.
Correlations with valence, arousal, and dominance are shown in the Appendix.\\
Four important results stand out:\\[2pt]
\noindent \textit{1. Vices are strongly emotional; virtues are mostly not.} Vice scores correlate moderately to strongly with negative emotions. Harm correlates highest with fear ($0.65$) and sadness ($0.61$); 
degradation with disgust ($0.63$); betrayal and cheating with anger and disgust. 
Further, cheating and harm have high negative correlations with joy and trust.
Lexically speaking, betrayal is also highly inversely correlated with trust, but surprisingly not correlated with joy.\footnote{Betrayal words often come from relationships. Many of them refer to closeness, intimacy, or allegiance: e.g., \textit{affair, seduce, infidelity}. Thus, some of these words are associated with joy. Betrayal words also include those that challenge (unjust/illegitimate) leadership, such as \textit{defector, whistleblower, dissident,} and {\it mutineer}. These often carry positive feelings associated with liberation, courage, and relief.}
Virtue scores, by contrast, correlate only weakly with most emotions, 
with the notable exception of C/F/L with trust. 
Trust seems to be the emotion of virtue. \\[2pt]
\noindent  \textit{2. Each vice has a distinct emotional profile.} Harm is the most emotionally intense vice, dominated by fear and sadness. Degradation is specifically tied to disgust. Cheating is marked most strongly by the absence of joy ($-0.58$, the largest negative correlation in the table). Betrayal is marked by a loss of trust. Subversion is the least emotional vice.\\[2pt]
\noindent \textit{3. Emotional Duality of Authority--Subversion.} Authority, a virtue, correlates positively with disgust ($0.36$) and sadness ($0.21$), whereas Subversion, a vice, correlates positively with trust ($0.28$). Examining the data shows that authority words include terms of tyranny, discipline, and enforcement, and subversion words include terms of collective action and solidarity. Further, much of the modern world, and indeed annotators from US and India are expected to view authority with mixed feelings.\\[2pt]
\noindent \textit{4. Moral foundations cannot be recovered from emotion lexicons.} Overall, the modest size of all these correlations shows that moral associations are largely distinct from discrete emotions and basic affective dimensions, so they cannot be recovered from lexicons of emotions alone.

These results show how moral words are woven into the affective fabric of language in adults. A natural question then is how and when this vocabulary is acquired by children.
     \begin{figure*}[t]
	     \centering
	     \includegraphics[width=\textwidth]{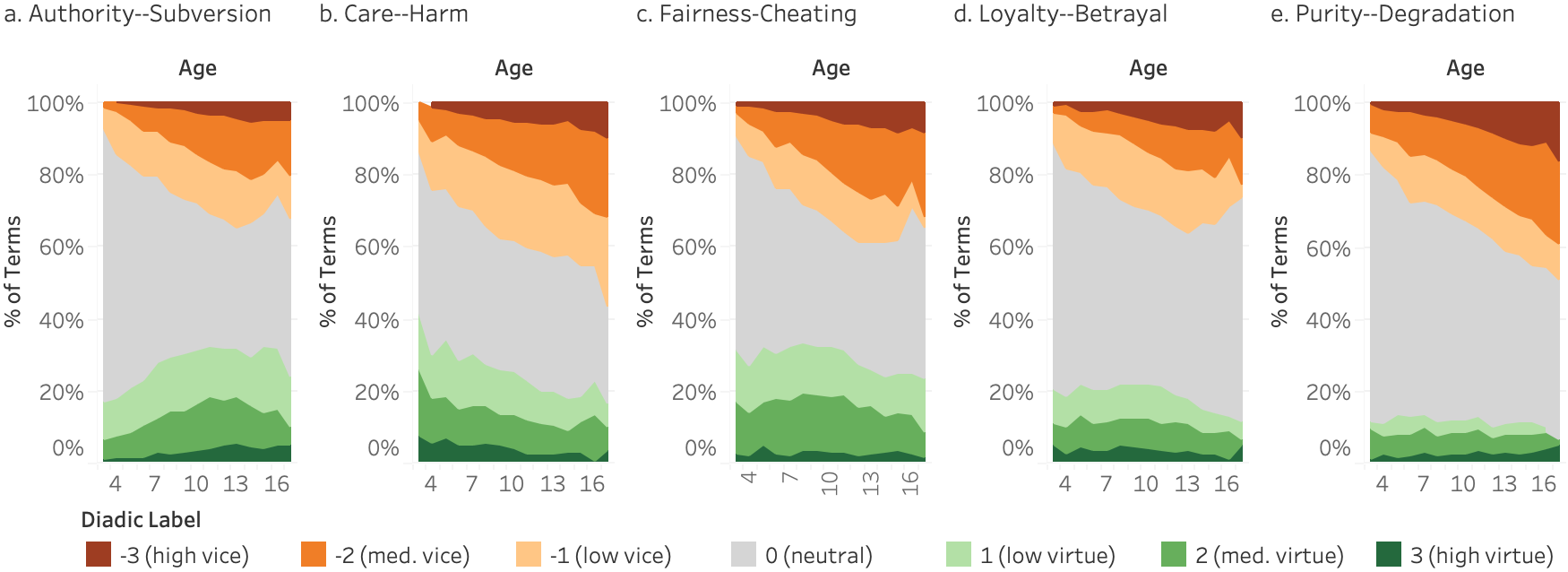}
      \caption{Stream charts of the percentages of words acquired in ages 3 to 17 pertaining to each of the MFs.}
	     \label{fig:wc-aoa}
	 \end{figure*}

\section{The Rate at which Children Acquire Moral Vocabulary}
\label{sec:children}
How and when moral understanding emerges remains contested. Classic `stage' theories placed moral reasoning relatively late in childhood (after required pre-requisite stages) \cite{isaacs1934moral,piaget2013moral, kohlberg1994stage}, whereas later work has shown that even preverbal infants evaluate helpers and hinderers \cite{hamlin2007social}. To complicate matters, recent large-scale studies have yielded mixed results \cite{lucca2025infants}. Far less is known about how children acquire the \textit{language} of morality---the words they use to understand, express, and negotiate right and wrong.

To shed light on this, we use MoraLex in combination with an age of acquisition (AoA) dataset \cite{kuperman2012age} to examine when children acquire MF-associated words. The AoA dataset is a list of $\sim$30k English words, each paired with the typical age at which the word is learned (acquired).

For this set of experiments, we use the dyadic labels for every MF: neutral (not associated), and low, medium, and high virtue and vice.
Figures \ref{fig:wc-aoa} a.\@ through e.\@ show stream plots of the percentages of  words in each dyadic class that children acquire at each age, for each of the MFs, respectively.

\noindent Some key results stand out:\\[2pt]
\noindent {\it 1. The proportion of moral words in our vocabulary increases with age.\\ 
2. The foundations differ in their trajectories.\\
3. Acquisition of Fairness words peaks at age 11; Authority and Loyalty at age 13; Purity at 15; and Care continually increases throughout.}\\
Across all five foundations, the share of neutral (not associated) words falls steadily with age. At ages 3--4, roughly 60--80\% of acquired words are neutral with respect to a given foundation. By late adolescence this drops to roughly 30--60\%. Thus, children not only learn more words as they age; a growing proportion of the words they learn carry moral meaning. Further, different MFs are dominant at different ages.\\[2pt]
\noindent  {\it 4. Early moral vocabulary leans toward virtue, especially for care (about 40\% at age 4).\\
5. Vice vocabulary grows with age, most sharply for harm and degradation.} Vice words grow from $\sim$10\% of new words at age 3 to 50--55\% by age 17. High-vice words (dark red) are nearly absent at the earliest ages and expand markedly in adolescence, particularly for purity and care.
When considering all vices as one big bucket (and all virtues as one), children learn an increasing vocabulary of violations with age, whereas words learned for upholding virtue remain relatively stable.\\[2pt]
\noindent {\bf Discussion.}
Our finding that care and fairness words are the most prevalent moral words in early vocabulary, and that early childhood words are disproportionately virtue words, is consistent with earlier moral psychology studies pointing to:  
core moral abilities appearing early; infants prefer helpers \cite{hamlin2007social}, toddlers expecting fair distributions \cite{schmidt2011fairness}, and preschoolers distinguishing moral from conventional transgressions \cite{turiel1983development, smetana1981preschool}. 
The mid-childhood rise of authority-virtue words coincides with increasing participation in rule-governed spaces such as schools and camps, where respect, obedience, and duty are taught.


Adults show a robust negativity bias. Negative events are perceived more important and differentiated than positive ones \cite{baumeister2001bad, rozin2001negativity}. 
Our results suggest that this rich differentiation of moral vice builds with the age of the child. The peak dominance of different foundations at different ages seems especially interesting and merits further study. 

\noindent {\bf Why these results matter.} First, they provide a large-scale, view of moral language acquisition. Prior developmental work has typically relied on small samples. 
Second, they show that each of the foundations has its own developmental timeline and its own balance of virtue and vice. 
Third, they have practical relevance. Children's media, educational materials, and age-appropriate content filters can be calibrated to the moral vocabulary children typically know at a given age. 

\section{Conclusion}
We introduced MoraLex, a repository of human ratings for word--moral foundation associations for over 26k English words. We showed that the ratings are remarkably consistent (split-half reliabilities of around 0.95). By examining the correlations of MFs with each other and with emotions, we showed that vice--vice correlations are markedly stronger than virtue--virtue ones; and vices are strongly emotional, whereas virtues mostly are not.
Further, each vice has a distinct emotion profile (e.g., harm's strong association with fear and sadness), whereas virtues are largely not emotional, with the exception of evoking trust.
Finally, we used MoraLex to show patterns of moral word acquisition
with age in children.

These results show that linking a large moral lexicon (possibly in combination with psycholinguistic and emotion resources) can shed new light on questions about how moral concepts are learned and how they manifest in language.
We expect MoraLex to enable a wide range of research and applied work in computational social science, digital humanities, communication studies, psycholinguistics, and moral psychology. For NLP, it provides both interpretable features for detecting moral content in text and a human-grounded benchmark for evaluating and aligning the moral sensibilities of language models.



\section{Limitations}
\label{sec:limitations}
MoraLex was created by crowdsourcing on Mechanical Turk. Thus,
its ratings may not be representative of the general population. This limitation is mitigated by the fact that norms obtained from large populations tend to be more robust than those obtained from a handful of people (even if they are experts or highly educated). Further, in this work we obtained ratings from annotators in both US and India and found their ratings to be highly correlated.

The Age of Acquisition norms \cite{kuperman2012age} are retrospective estimates by adults. 
Many MF-associated words are also polysemous (e.g., \textit{dirty}, \textit{hurt}), so a young child may know a word's literal meaning before its moral one. Future work could validate these trends with child-directed and child-produced speech corpora such as CHILDES \cite{macwhinney2014childes}.


\section{Ethics and Data Statement}
\label{sec:ethics}

The crowd-sourced task presented in this paper was approved by our Institutional Research Ethics Board. 
 Our annotation process stored no information about annotator identity and as such there is no privacy risk to them.  The individual words selected did not pose any risks beyond the risks of occasionally reading text on the internet. 
 The annotators were free to do as many word annotations as they wished. The instructions included a brief description of the purpose of the task.

Moral assessments are complex, nuanced, and often instantaneous mental judgments. Additionally, each individual may use language to convey these assessments slightly differently.
This is not unlike emotional language.
See \citet{Mohammad23ethicslex} for a discussion of good practices and ethical considerations when using emotion lexicons---much of which applies directly to moral lexicons as well. 
We discuss below notable ethical considerations when computationally analyzing moral language through language. 

Importantly, MoraLex should not be used as a standalone tool for detecting morality of individuals or individual utterances.
Lexical resources such as MoraLex, MFD2, and the NRC Emotion Lexicon are best suited to study broad trends in language, aggregating information from tens of thousands of utterances.
Their use in applied settings requires appropriate contextualization and care. 


\begin{compactenum}
    \item \textit{Coverage:} MoraLex has entries for a large number of words.
    Yet, the words included do not cover all domains, genres, and people of different locations, socio-economic strata, etc.\@ equally. It likely includes more of the vocabulary common in the United States with socio-economic and educational backgrounds that allow for technology access.
 
    \item \textit{Word Senses and Dominant Sense Priors:} Words when used in different senses and contexts may be associated differently with moral foundations. The entries in MoraLex pertain to the predominant senses of the words.
    Note also that word sense distribution in text tends to be highly skewed: one sense is usually highly dominant.
However, in specialized domains, some terms might have a different dominant sense than in general usage. Entries in the lexicon for such terms should be appropriately updated or removed. 
Further, any conclusions using the lexicon should be made based on relative change of associations using a large number of textual tokens. For example, if there is a marked increase in authority words from one period to the next, where each period has thousands of word tokens, then the impact of word sense ambiguity is minimal \cite{teodorescu-mohammad-2023-evaluating}.
(See also: the last two bullets.)

    \item \textit{Not Immutable:} MoraLex scores do not indicate an inherent unchangeable attribute. The associations can change with time (e.g., the decrease in (misguided) immorality associated with \textit{inter-race relationships} over the last 100 years). However, the lexicon entries are largely fixed. They pertain to the time they are created. However, they can be updated with time.
  
    \item \textit{Socio-Cultural Biases:} The annotations for moral norms capture various human biases. These biases may be systematically different for different socio-cultural groups. Our data was annotated by mostly US and Indian English speakers, but even within these countries there are many diverse socio-cultural groups.
    Notably, crowd annotators on Amazon Mechanical Turk do not reflect populations at large. In the US for example, they tend to skew towards male, white, and younger people. However, compared to studies that involve just a handful of annotators, crowd annotations benefit from drawing on hundreds and thousands of annotators (such as this work). 
 
    \item \textit{Inappropriate Biases:} Our biases impact how we view the world, and some of the biases may be inappropriate. For example, one may have race or gender-related biases that may percolate subtly into one's notions of morality associated with words. 
    Our dataset curation was careful to avoid words from problematic sources. We also ask people annotate terms based on what most English speakers think (as opposed to what they themselves think). This helps to some extent, but the lexicon may still capture some historical morality associations with certain identity groups. This can  be useful for some socio-cultural studies; but we also caution that MoraLex associations with identity groups be carefully contextualized to avoid false conclusions.    
  
    \item \textit{Perceptions (not “right” or “correct” labels):} Our goal here was to identify common perceptions word--foundation association. These are not meant to be ``correct'' or ``right'' answers, but rather what the majority of the annotators believe based on their intuitions of the English language.
   
    \item \textit{Avoid Essentialism:} When using the lexicon, it is more appropriate to make quantitative claims about moral word usage rather than the morality of the speakers. For example, {\it `the use of loyalty words in the context of the target group grew by 20\%'} rather than {\it `loyalty in the target group grew by 20\%'}. In certain contexts, and with additional information, the inferences from word usage can be used to make broader claims. 
\item \textit{Avoid Overclaiming:} Inferences drawn from larger amounts of text are often more reliable than those drawn from small amounts of text.
 For example, {\it `the use of purity words grew by 20\%'} is informative when determined from hundreds, thousands, tens of thousands, or more instances. Do not draw inferences about a single sentence or utterance from the MoraLex associations of its constituent words.
\item \textit{Embrace Comparative Analyses:} Comparative analyses can be much more useful than stand-alone analyses. Often, MoraLex word counts and percentages on their own are not very useful. 
For example, {\it `the use of purity words grew by 20\% when compared to [data from last year, data from a different person, etc.]'} is more useful than just saying {\it `on average, 5 purity words were used in every 100 words'}.
\end{compactenum}
\noindent Finally, we recommend careful examination of moral psychology literature to better understand how moral foundations are framed, identified, and studied, to get a sense of their power as well as limitations, before any applied work.


\bibliography{references}
\bibliographystyle{acl_natbib}

\newpage

\appendix

\section{APPENDIX}
\label{appendix-a}

\subsection{Supplementary Figures and Tables}

\begin{figure*}[t]
	     \centering
	     \includegraphics[width=0.85\textwidth]{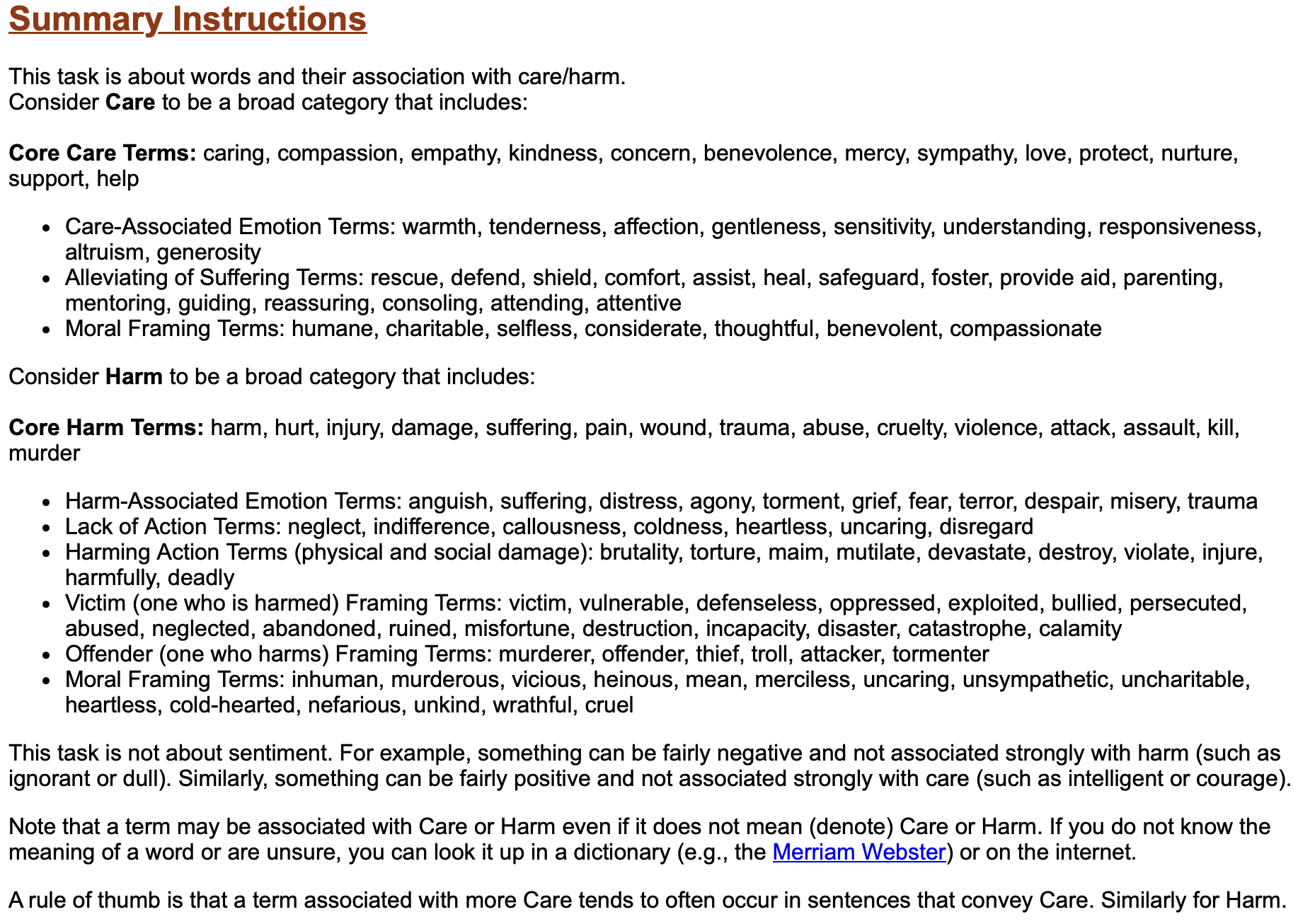}
	     \caption{Annotation Instructions: Care--harm.}
	     \label{fig:care-instr}

	 \end{figure*}

\begin{figure*}[t]
	     \centering
	     \includegraphics[width=0.85\textwidth]{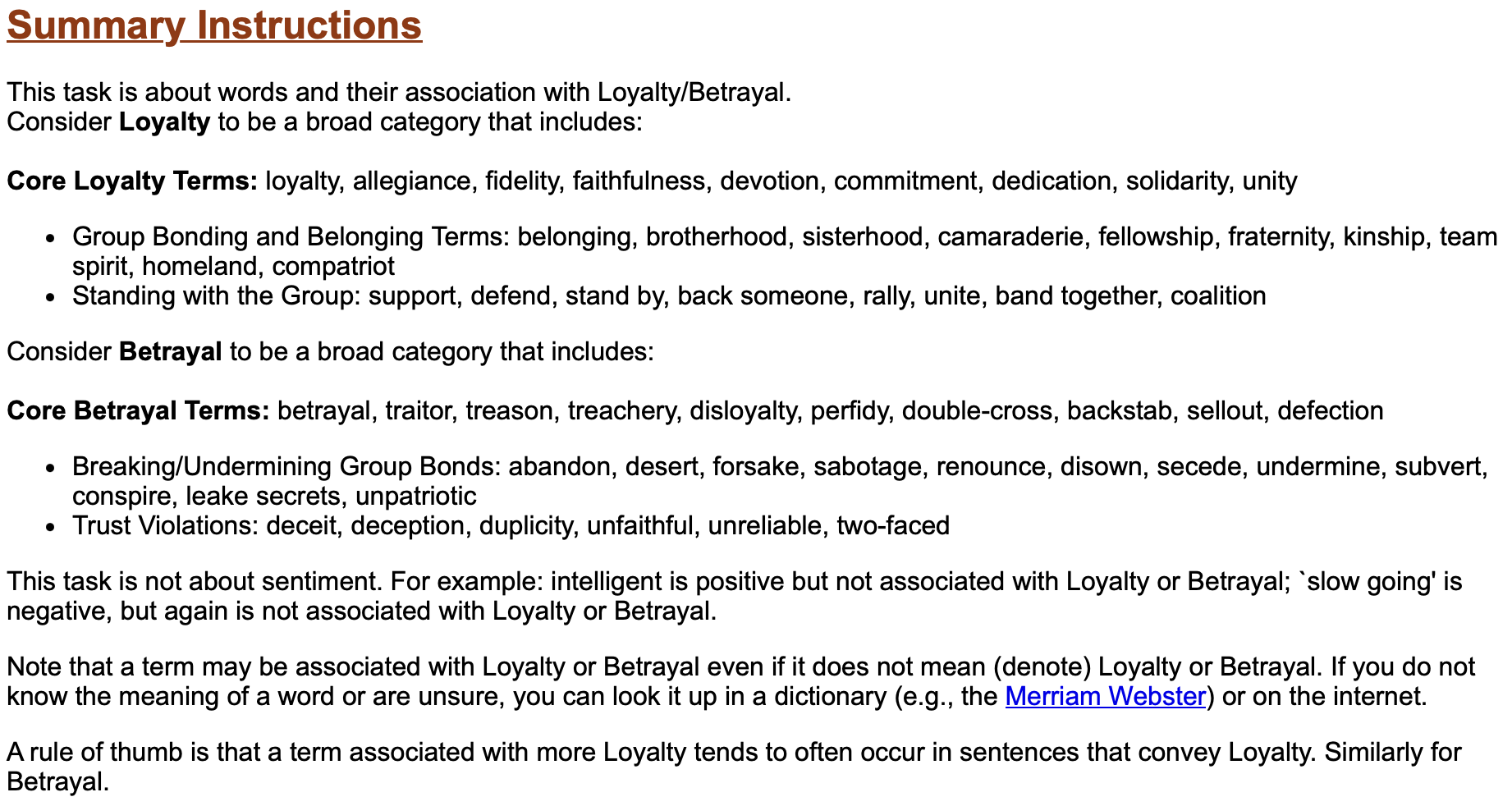}
	     \caption{Annotation Instructions: Loyalty--Betrayal.}
	     \label{fig:loyal-instr}

	 \end{figure*}

\begin{figure*}[t]
	     \centering
	     \includegraphics[width=0.85\textwidth]{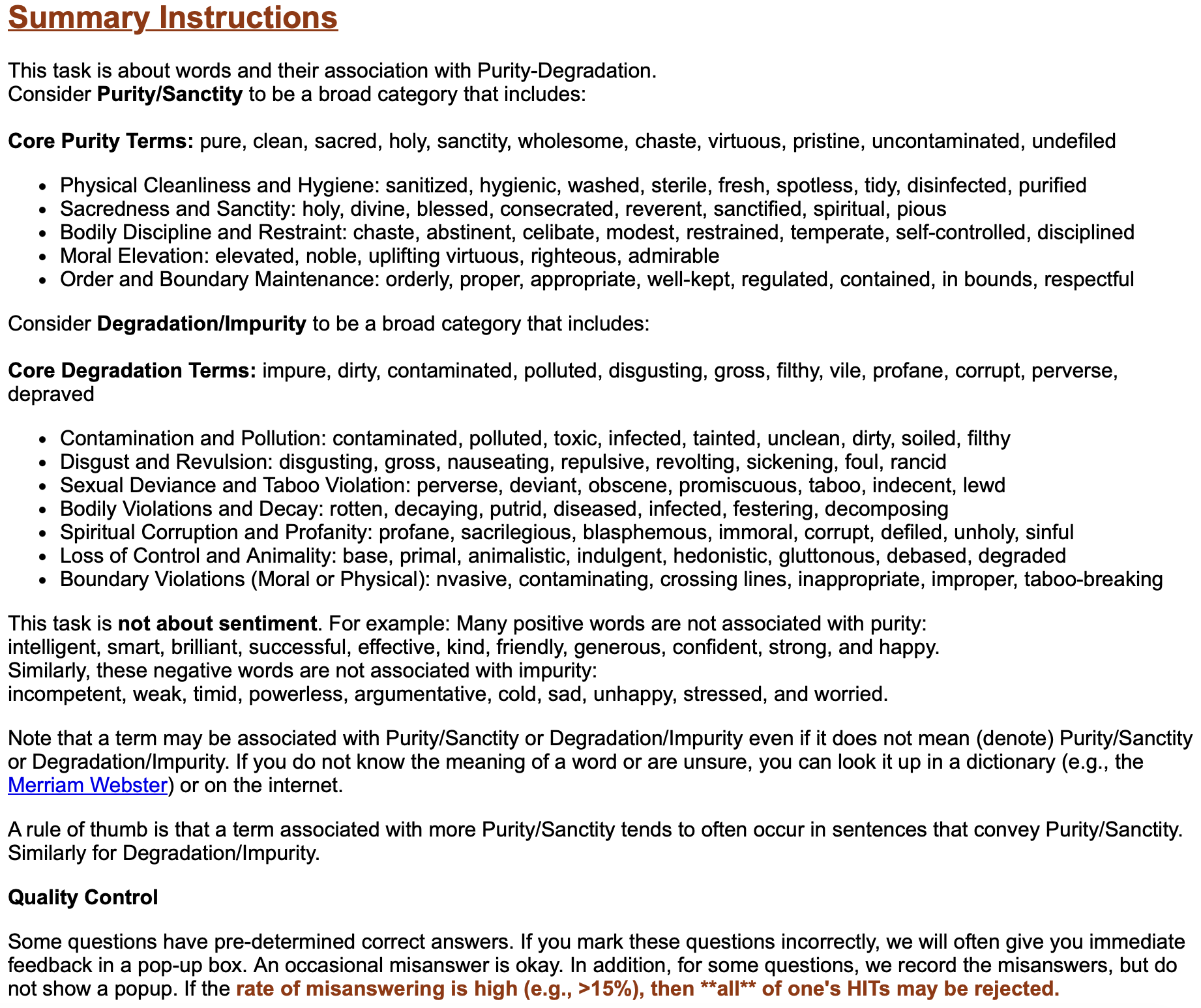}
	     \caption{Annotation Instructions: Purity--Degradation.}
	     \label{fig:pure-instr}

	 \end{figure*}

\begin{figure}[t]
	     \centering
	     \includegraphics[width=0.45\textwidth]{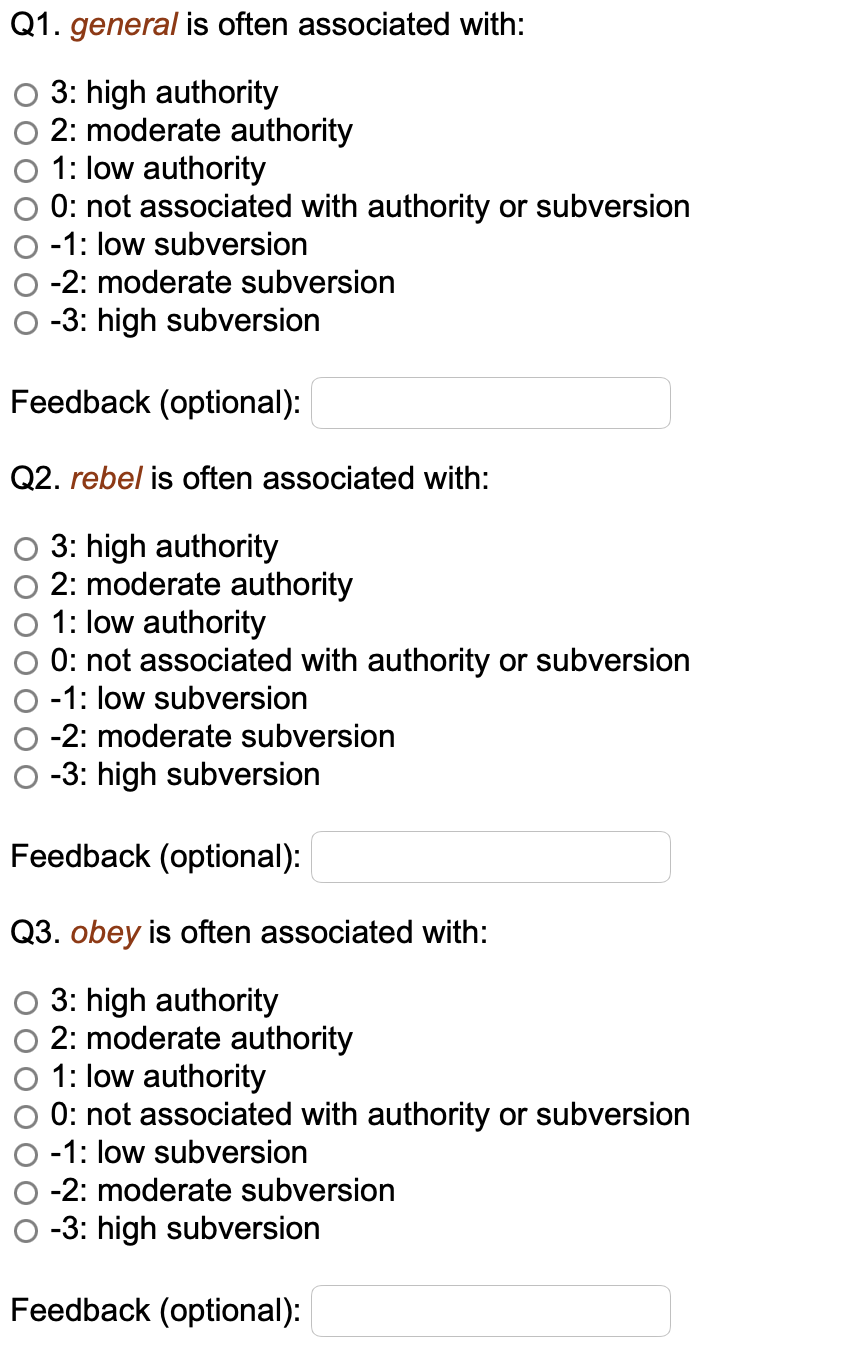}
	     \caption{Example Annotation Questions: Authority--Subversion.}
	     \label{fig:auth-Q}

	 \end{figure}

\begin{figure}[t]
	     \centering
	     \includegraphics[width=0.45\textwidth]{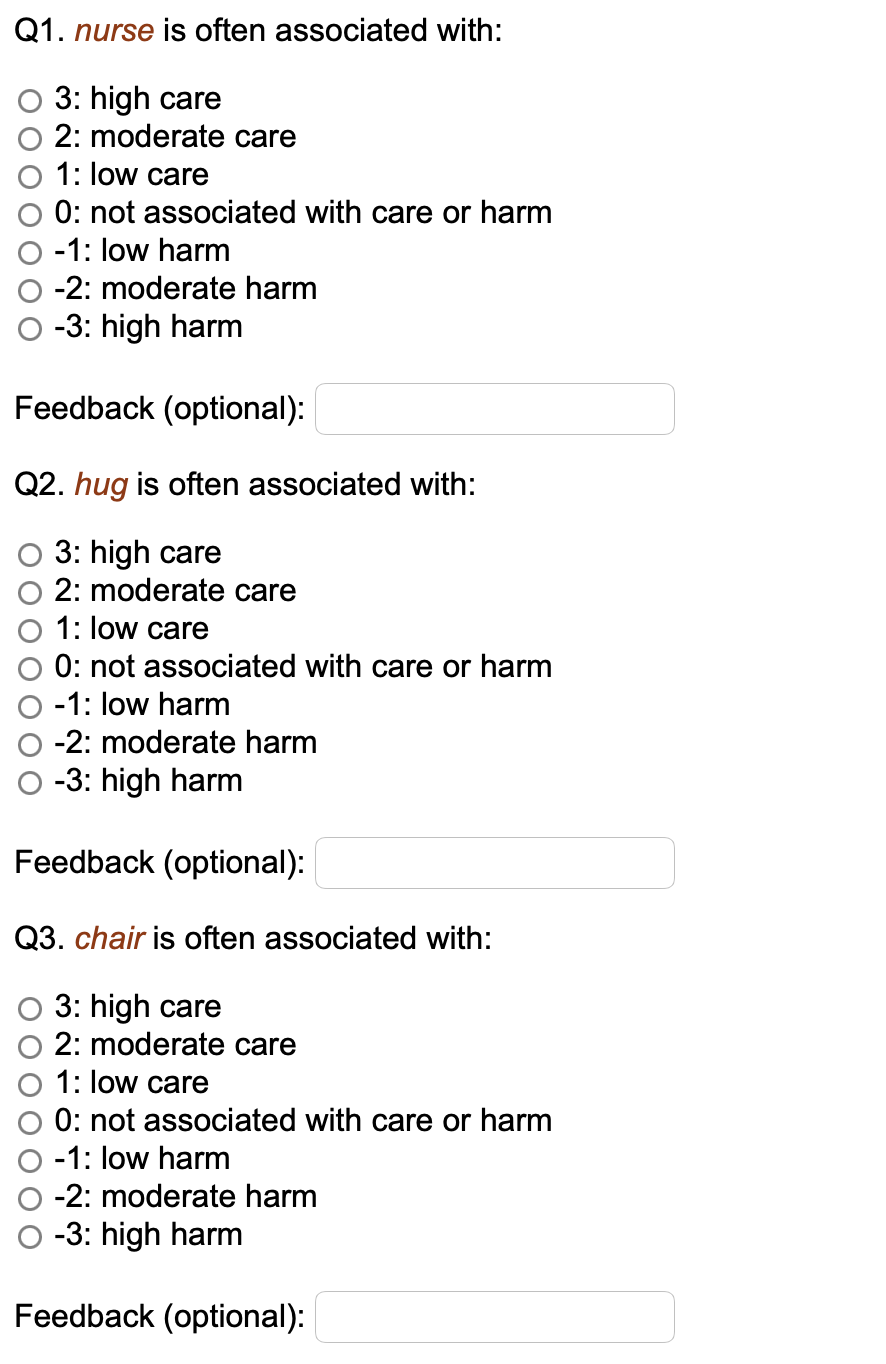}
	     \caption{Example Annotation Questions: Care--Harm.}
	     \label{fig:care-Q}

	 \end{figure}

\begin{figure}[t]
	     \centering
	     \includegraphics[width=0.45\textwidth]{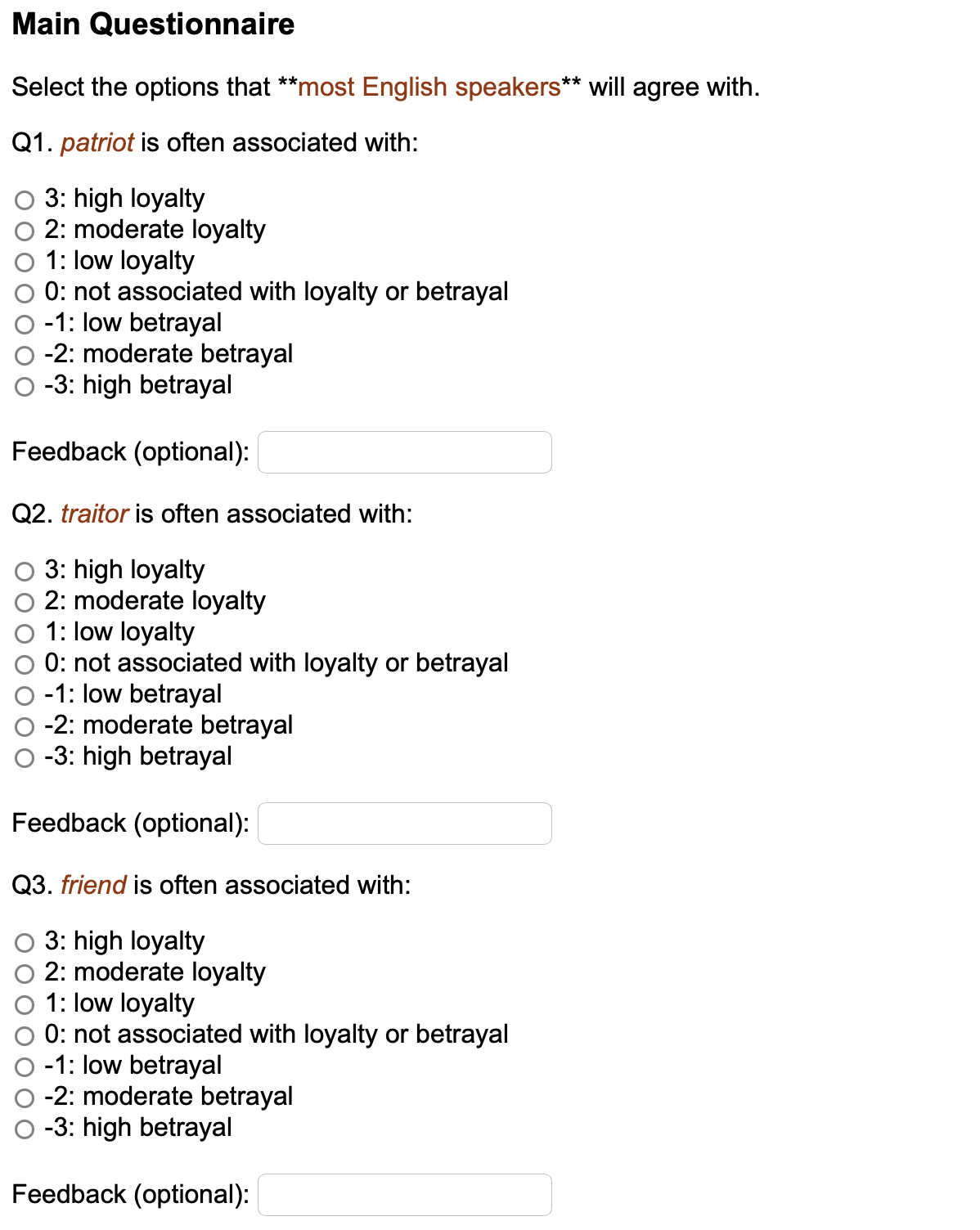}
	     \caption{Example Annotation Questions: Loyalty--Betrayal.}
	     \label{fig:loyal-Q}

	 \end{figure}

\begin{figure}[t]
	     \centering
	     \includegraphics[width=0.45\textwidth]{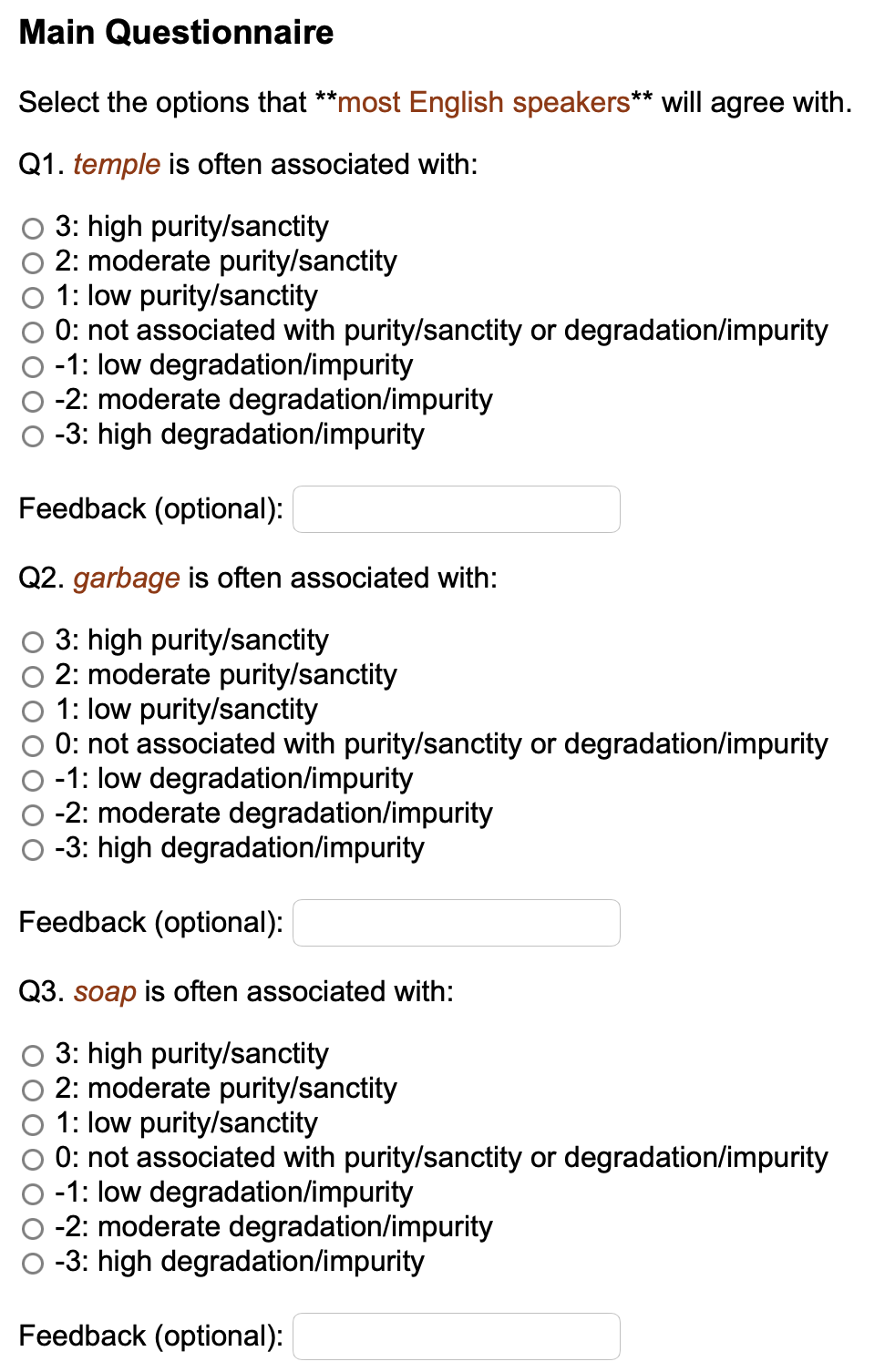}
	     \caption{Example Annotation Questions: Purity--Degradation.}
	     \label{fig:pure-Q}

	 \end{figure}

\paragraph{AMT Questionnaires}
Screenshots of the questionnaires, detailed instructions, examples, and sample questions presented to the annotators are shown in Figures \ref{fig:care-instr} through \ref{fig:pure-Q}.\footnote{The Trust/Fairness-Untrustworthiness/Cheating annotations were  obtained as part of the Words of Warmth Project \cite{mohammad-2025-words}. Warmth and Competence are considered the primary dimensions of social cognition; and Trustworthiness/Fairness and Social Warmth are considered to together capture Warmth.} 

Participants were informed that they may work on as many instances as they wish. 

\paragraph{Example Entries in MoraLex} Tables \ref{tab:eg-A} through \ref{tab:eg-P} show randomly drawn example entries (dyadic scores) from MoraLex for each of the five foundations, respectively.

\begin{figure}[t]
	     \centering
	     \includegraphics[width=0.4\textwidth]{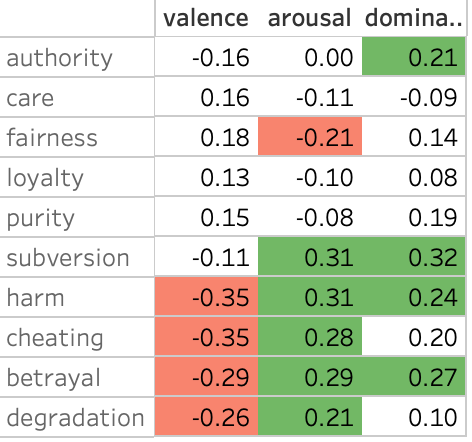}
      \caption{Pearson correlations of virtues and vices with valence, arousal, and dominance (virtues and vice scores from MoraLex and VAD scores from NRC VAD Lexicon v2).}
	     \label{fig:mfvv-vad}
	 \end{figure}

\paragraph{MF--VAD Correlations} Figure \ref{fig:mfvv-vad} shows the correlations of the virtues and vices with the affective dimensions of valence (V), arousal (A), and dominance (D). VAD scores are taken from the NRC VAD Lexicon v2 \cite{vad-v2}.

The virtues are largely not correlated with affect, with the exception of a very slight correlation of authority with dominance, and fairness inversely with arousal.
In contrast, the vices have relatively stronger correlations with emotions: all of them have slight correlations with arousal; subversion, harm, and betrayal with dominance; and vices (except subversion) inversely with valence. 

This mirrors the asymmetry we observed for discrete emotions. Wrongdoing is affectively charged, while goodness is affectively mild.

Overall, the modest size of all these correlations shows that moral associations are largely distinct from basic affective dimensions, so they cannot be recovered from valence, arousal, or dominance lexicons alone.

\subsection{Computational Resources and Carbon Footprint}
All of the experiments described in the paper were conducted on an average personal laptop.

\clearpage


\begin{figure*}[t]
	     \centering
	     \includegraphics[width=0.85\textwidth]{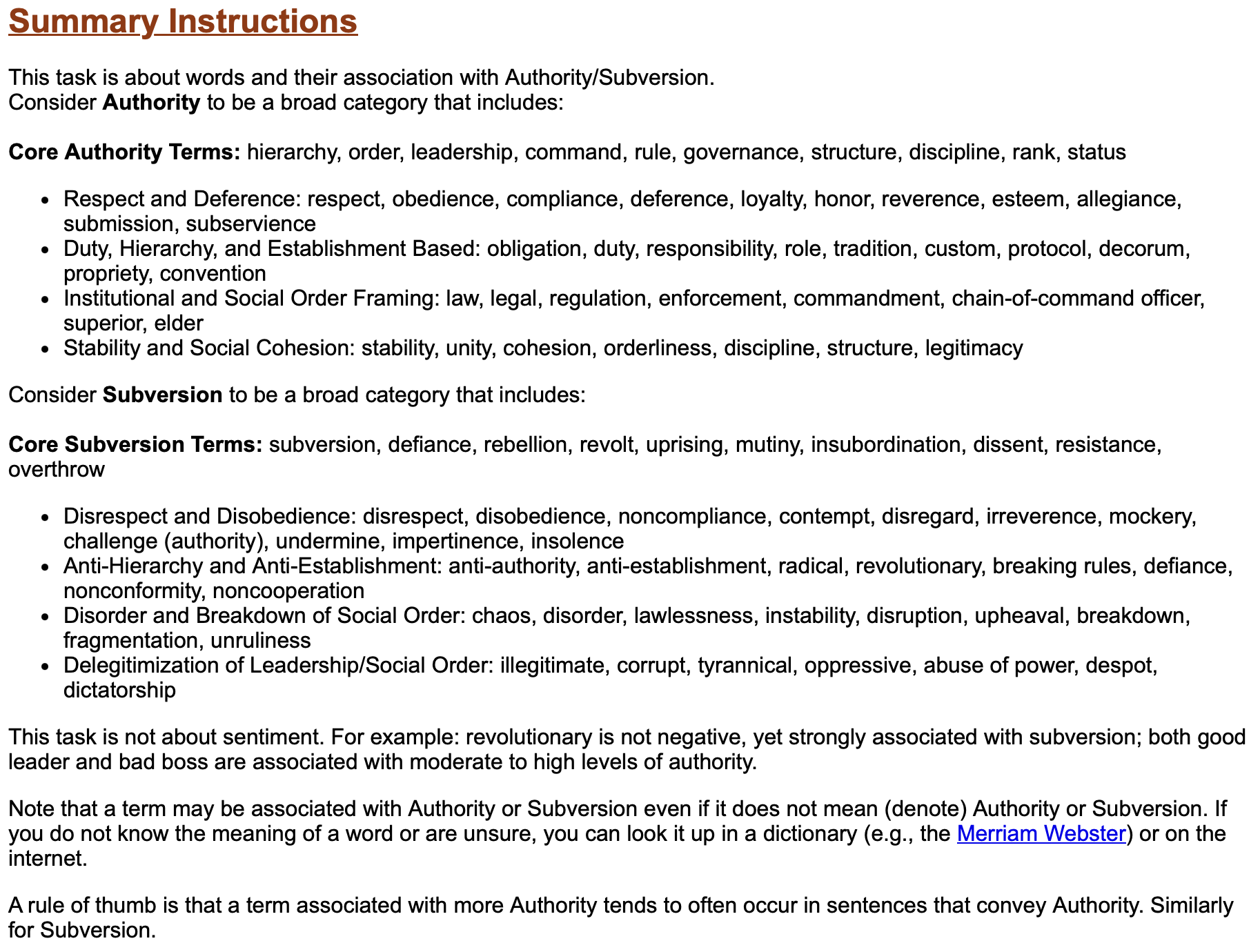}
	     \caption{Annotation Instructions: Authority--Subversion.}
	     \label{fig:auth-instr}

	 \end{figure*}

\begin{table}[t]
\centering
{\small
\begin{tabular}{lr}
\hline
\bf Word	&\bf A--S\\ \hline

almightiness	&3.00\\
authorize	&3.00\\
forbidder	&2.90\\
omnipresence	&2.67\\
colonialism	&2.60\\
altarpiece	&2.56\\
highborn	&2.40\\
pedagogically	&2.00\\
conservator	&2.00\\
failsafe	&2.00\\
parade	&1.89\\
expositor	&1.80\\
society	&1.78\\
levelheaded	&1.70\\
officious	&1.70\\
chronicler	&1.70\\
purveyor	&1.67\\
rationale	&1.67\\
brainchild	&1.60\\
refinement	&1.60\\
acceptableness	&1.60\\
reputably	&1.56\\
arrange	&1.56\\
decency	&1.50\\
accustom	&1.50\\
aggregate	&1.50\\
installer	&0.90\\
helical	&0.11\\
ponder	&0.10\\
reptile	&0.00\\
insipidity	&-0.10\\
overplay	&-0.50\\
unconstrained	&-1.50\\
apoplectic	&-1.63\\
squander	&-1.70\\
equality	&-1.71\\
rejection	&-1.75\\
unregistered	&-1.78\\
prick	&-1.80\\
inequitably	&-1.90\\
hosed	&-2.00\\
twofaced	&-2.00\\
overregulation	&-2.00\\
denouncement	&-2.00\\
unchastely	&-2.00\\
mobster	&-2.20\\
backstab	&-2.22\\
infector	&-2.33\\
burglar	&-2.40\\
recalcitrant	&-2.50\\
abolitionary	&-2.67\\
disembowelment	&-2.75\\
nihilist	&-2.80\\
militants	&-2.89\\
disobediently	&-2.90\\
incineration	&-3.00\\
\hline
\end{tabular}
\caption{\label{tab:eg-A} {Authority--Subversion: Randomly sampled terms and their scores.}}
}
\end{table}

\begin{table}[t]
\centering
{\small
\begin{tabular}{lr}
\hline
\bf Word	&\bf C--H\\ \hline 
cradle	&3.00\\
tenderly	&3.00\\
motherly	&3.00\\
wholesomeness	&2.90\\
teaching	&2.67\\
unconditionally	&2.67\\
celebrating	&2.56\\
grandpapa	&2.50\\
immunity	&2.50\\
lovely	&2.44\\
reintegrate	&2.00\\
commemoration	&1.89\\
reconcilability	&1.50\\
hatchability	&0.40\\
emboss	&0.29\\
torridly	&-0.10\\
kingless	&-0.22\\
poo	&-0.40\\
swore	&-0.89\\
pierce	&-1.50\\
anarchism	&-1.56\\
unpardoned	&-1.63\\
thoughtlessness	&-1.63\\
sad	&-1.78\\
irretrievably	&-1.80\\
invalidation	&-1.88\\
botched	&-1.89\\
chastisement	&-1.89\\
afire	&-1.89\\
bled	&-1.90\\
blade	&-1.90\\
exclusionary	&-1.90\\
pyre	&-2.00\\
beastliness	&-2.00\\
illicitness	&-2.00\\
deviousness	&-2.00\\
slapping	&-2.00\\
deprivation	&-2.11\\
enrage	&-2.22\\
malnourish	&-2.22\\
revilement	&-2.30\\
thuggish	&-2.33\\
cannibalization	&-2.50\\
frightfulness	&-2.62\\
retarded	&-2.67\\
grievousness	&-2.67\\
demonic	&-2.70\\
paraplegia	&-2.80\\
malefaction	&-2.80\\
assault	&-2.89\\
persecute	&-2.89\\
malignity	&-2.90\\
cruelness	&-3.00\\
psychopath	&-3.00\\
deathblow	&-3.00\\
torturer	&-3.00\\
\hline
\end{tabular}
\caption{\label{tab:eg-C} {Care--Harm: Randomly sampled terms and their scores.}}
}
\end{table}

\begin{table}[t]
\centering
{\small
\begin{tabular}{lr}
\hline
\bf Word	&\bf F--Ch \\ \hline

stalwartness	&3.00\\
unfaltering	&2.92\\
sincerity	&2.83\\
bloom	&2.75\\
holiness	&2.69\\
unprejudiced	&2.67\\
venerable	&2.67\\
transparence	&2.58\\
chivalrously	&2.45\\
trusting	&2.42\\
brotherliness	&2.40\\
empower	&2.33\\
promptly	&2.30\\
teachable	&2.25\\
insure	&2.25\\
acceptable	&2.10\\
gifted	&2.00\\
fastidiousness	&1.92\\
sister	&1.92\\
baptism	&1.83\\
superintendant	&1.75\\
paternal	&1.73\\
adult	&1.67\\
autonomously	&1.64\\
bibliophilic	&1.54\\
parish	&1.50\\
giggly	&0.18\\
moonbeam	&0.08\\
heaviness	&-0.12\\
pucker	&-0.25\\
ambivalence	&-0.27\\
quagmire	&-1.54\\
cannily	&-1.56\\
undiplomatic	&-1.64\\
payoff	&-1.64\\
unmethodically	&-1.75\\
slap	&-1.92\\
destabilization	&-2.00\\
demotivate	&-2.00\\
unaccountable	&-2.11\\
adulterated	&-2.18\\
defamed	&-2.27\\
ingloriously	&-2.30\\
racialist	&-2.36\\
contaminated	&-2.40\\
dumbasses	&-2.50\\
gangster	&-2.64\\
sinful	&-2.67\\
psychosis	&-2.73\\
debauchedness	&-2.75\\
adulterator	&-2.82\\
scum	&-2.83\\
homophobic	&-2.83\\
coconspirator	&-3.00\\
fucktard	&-3.00\\
bribery	&-3.00\\
odiously	&-3.00\\
genocide	&-3.00\\
massacre	&-3.00\\

\hline
\end{tabular}
\caption{\label{tab:eg-F} {Fairness--Cheating: Randomly sampled terms and their scores.}}
}
\end{table}

\begin{table}[t]
\centering
{\small
\begin{tabular}{lr}
\hline
\bf Word	&\bf L--B \\\hline

steadfastly	&3.00\\
unify	&3.00\\
respectworthy	&2.89\\
benevolence	&2.80\\
peacekeeper	&2.80\\
coronation	&2.78\\
reciprocation	&2.75\\
ethically	&2.70\\
mentor	&2.67\\
advocator	&2.60\\
divine	&2.57\\
honoree	&2.57\\
passionately	&2.50\\
reelect	&2.50\\
guiding	&2.44\\
psalm	&2.44\\
sponsor	&2.40\\
fortify	&2.33\\
wellspring	&2.29\\
philanthropically	&2.29\\
credentials	&2.29\\
adopt	&2.20\\
punctual	&2.00\\
purification	&1.90\\
reparatory	&1.90\\
nonbelligerent	&1.80\\
heed	&1.78\\
beneficial	&1.67\\
constitutionally	&1.60\\
technologist	&0.00\\
trimmer	&-0.40\\
barfly	&-0.70\\
shamefacedness	&-0.89\\
plunged	&-1.50\\
butthead	&-1.50\\
secretiveness	&-1.56\\
embroil	&-1.70\\
sanctimoniousness	&-1.70\\
repressiveness	&-1.78\\
scandalize	&-1.80\\
sneaking	&-2.00\\
ungrateful	&-2.10\\
neglectful	&-2.12\\
pirate	&-2.20\\
reprehensible	&-2.20\\
conspired	&-2.30\\
ingrate	&-2.50\\
slanderous	&-2.50\\
sadomasochistic	&-2.56\\
lie	&-2.60\\
stole	&-2.60\\
denunciator	&-2.67\\
rampage	&-2.70\\
dishonestly	&-2.70\\
captor	&-2.70\\
extortive	&-3.00\\
apostasy	&-3.00\\
conman	&-3.00\\
patricide	&-3.00\\

\hline
\end{tabular}
\caption{\label{tab:eg-L} {Loyalty--Betrayal: Randomly sampled terms and their scores.}}
}
\end{table}

\begin{table}[t]
\centering
{\small
\begin{tabular}{lr}
\hline
\bf Word	&\bf P--D \\\hline
 
uprightness	&3.00\\
purity	&3.00\\
bible	&3.00\\
meritorious	&3.00\\
newborn	&2.80\\
hermitage	&2.75\\
unambiguousness	&2.75\\
rightness &2.60\\
unprejudiced &2.40\\
dryclean	&2.20\\
heed	&2.00\\
prized	&2.00\\
dignify	&2.00\\
wonderland	&1.80\\
patrimonial	&1.80\\
rose	&1.75\\
lawful	&1.67\\
rise	&1.33\\
pregnancy	&1.33\\
admirable	&1.02\\
bright	&0.74\\
rested	&0.67\\
repatriate	&0.33\\
outstanding	&0.29\\
pattern	&0.06\\
efficient	&0.02\\
joyful	&0.01\\
gig	&0.00\\
anxious	&0.00\\
sociable	&0.00\\
rhyme	&0.00\\
powerboat	&0.00\\
inciter	&-1.00\\
antidemocratic	&-1.25\\
mean	&-1.29\\
disenchant	&-1.33\\
freakily	&-1.33\\
screwball	&-1.50\\
malaise	&-1.60\\
ramshackle	&-1.67\\
unclothed	&-1.67\\
callowness	&-1.67\\
bewitch	&-1.75\\
materialistically	&-1.80\\
neanderthal	&-1.80\\
shakedown	&-1.80\\
wrongdoer	&-2.00\\
disrespect	&-2.00\\
boozy	&-2.00\\
saboteur	&-2.00\\
mold	&-2.09\\
crematory	&-2.33\\
maniacally	&-2.33\\
felon	&-2.40\\
sedition	&-2.40\\
gastroenteritis	&-2.40\\
dermatitis	&-2.67\\
indecent	&-2.77\\
hedonistic	&-2.87\\
backstab	&-2.80\\
firebomb	&-3.00\\
bubonic	&-3.00\\
immorally	&-3.00\\
lowlife	&-3.00\\
promiscuously	&-3.00\\
\hline
\end{tabular}
\caption{\label{tab:eg-P} {Purity--Degradation: Randomly sampled terms and their scores.}}
}
\end{table}



\end{document}